\documentclass[letterpaper,10pt,conference]{ieeeconf}

\IEEEoverridecommandlockouts
\usepackage{amsmath,amssymb}
\usepackage{booktabs}
\usepackage{tabularx}
\usepackage{cite}
\usepackage{graphicx}
\usepackage[table]{xcolor}
\definecolor{egHm0}{HTML}{F7FAFC}
\definecolor{egHm1}{HTML}{EDF3FA}
\definecolor{egHm2}{HTML}{DEEAF7}
\definecolor{egHm3}{HTML}{CBE0F4}
\definecolor{egHm4}{HTML}{B4D3F0}
\definecolor{egHm5}{HTML}{9AC4EB}
\AtBeginDocument{\setlength{\abovedisplayskip}{4pt plus 1pt minus 1pt}\setlength{\belowdisplayskip}{4pt plus 1pt minus 1pt}}
\usepackage{url}
\usepackage[hidelinks]{hyperref}

\title{\LARGE \bf
EventGate: Hand--Object Interaction-Weighted Event Gating for Proactive Robotic Assistance
}

\author{Lisheng Chen, Fengkai Liu, Liyun Zhang\textsuperscript{\textdagger}%
  \thanks{\textsuperscript{\textdagger}Corresponding author: Liyun Zhang.}}

\begin{document}
\bstctlcite{EventGateBSTControl}

\maketitle
\thispagestyle{empty}
\pagestyle{empty}

\begin{abstract}
\normalfont
Conventional request-driven human--robot interaction (HRI) relies on user-issued requests to initiate robotic assistance. During collaborative manipulation, task-directed human behavior provides visual cues about unexpressed assistance needs. In dynamic workspaces, background motion can obscure task-state transitions, and continuous semantic reasoning incurs computation outside task-relevant event windows. We propose EventGate, a world model-based gating framework that selects event windows from observed human behavior for targeted assessment of assistance needs. The proposed InteractFormer combines object-centric prediction with hand--object interaction weighting to localize task-state transitions within coarse motion intervals. Evaluations spanning dynamic assembly scenes, real-world manipulation tasks, and physical tool delivery demonstrate the effectiveness of the proposed framework. By restricting semantic reasoning to selected event windows, EventGate limits redundant inference and supports timely proactive robotic assistance.
\end{abstract}

\vspace{2pt}
{\centering\textbf{Keywords:} human--robot interaction, proactive assistance,
world model, event gating, hand--object interaction weighting,
vision--language--action\par}
\vspace{2pt}

\begin{figure}[!t]
  \centering
  \includegraphics[width=\columnwidth]{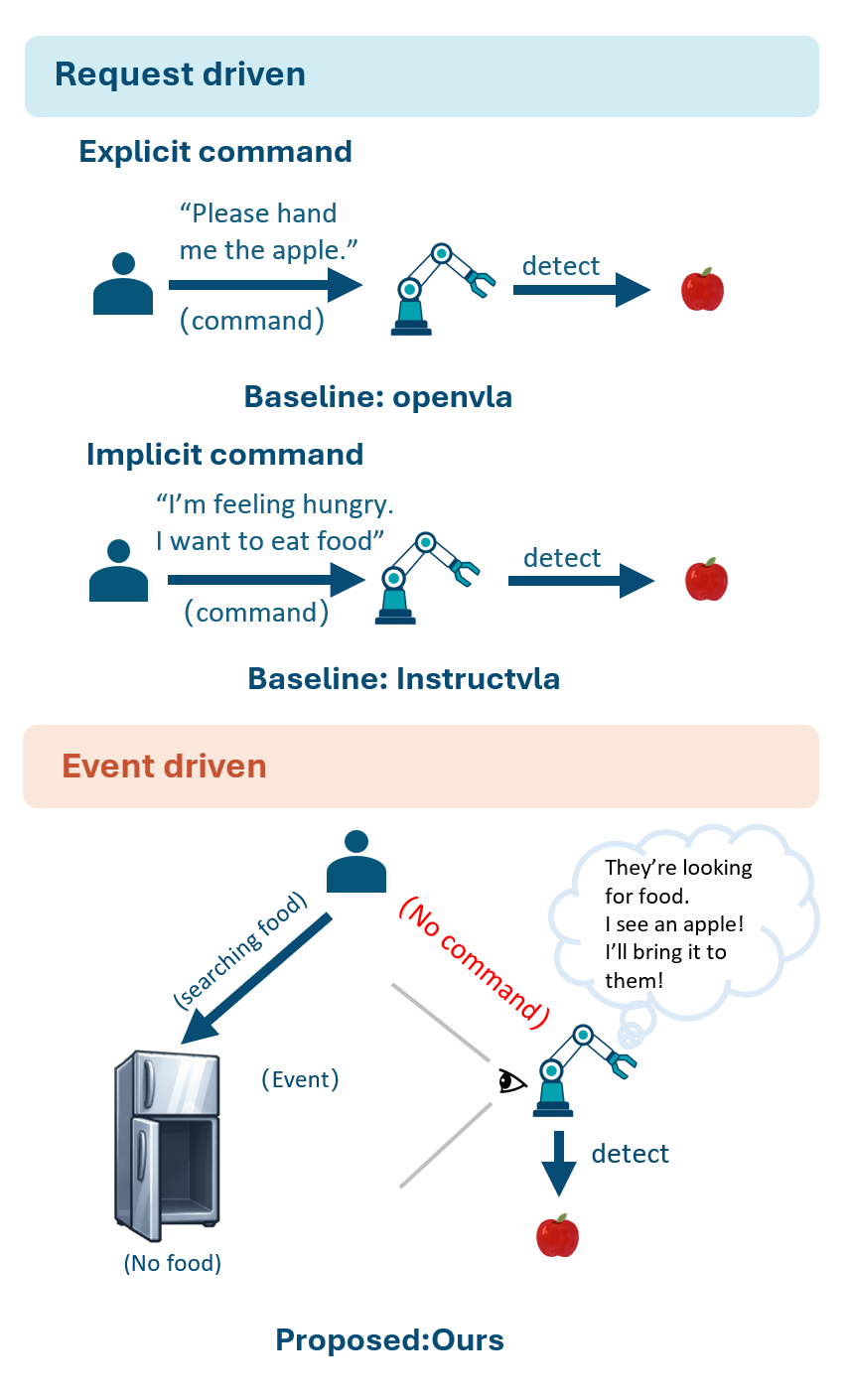}
  \caption{Request-driven and event-driven assistance. Request-driven
  baselines act on user-supplied explicit or implicit cues, whereas EventGate
  uses observed task-state transitions to initiate semantic assessment without
  a user-issued command.}
  \label{fig:motivation}
\end{figure}

\section{Introduction}
\label{sec:introduction}

A collaborative workspace is almost always in motion, yet help is rarely needed.
In our dynamic assembly evaluation, only 8.47\% of segments call for assistance,
and triggering on motion without object-level confirmation raises this
proportion to only 20.54\% (Table~\ref{tab:gating-ablation}). Seeing that
something moved therefore says little about whether a person needs help. The
person may not say so either: hands and attention are on the task, and the need
appears first in the interaction itself, as when someone aligns a screw,
searches a toolbox, and finds no screwdriver.

Request-driven human--robot interaction (HRI) avoids this problem by waiting for
a command (Fig.~\ref{fig:motivation}, top), which fixes both the moment and the
goal of assistance. Vision--language--action (VLA) systems build on such a cue
to provide goal-conditioned planning and control
\cite{Kim2024OpenVLA,Black2025Pi05,Zawalski2024ECoT}. Without a command, three
questions remain open. When should a robot start reasoning about assistance?
Which of the many visible changes should count as evidence? And is such evidence
enough to assist as appropriately as a robot that has been told what to do?

Prior event-driven assistance infers goals from workspace state changes in
tabletop tasks~\cite{Liu2026EventDriven,Liu2026StateChanges}. In dynamic
workspaces, background motion and camera movement can obscure these changes.
Object-centric models such as SAVi and SlotFormer represent and predict scenes
as sets of object slots~\cite{Kipf2022Conditional,Wu2023SlotFormer}, but
uniformly pooling slot-wise prediction errors gives every visible entity equal
influence on the event score. Background or inactive-object changes can
therefore mask or inflate the evidence produced by the interaction that matters.

Our key insight is that evidence of need lies not in how much the scene changes,
but in whether the objects involved in the person's hand interaction change in a
way that their recent dynamics do not predict. We introduce EventGate, a world model-based event-gating framework that lets
observed events, rather than user commands, initiate assistance. An
optical-flow motion proposal gate (OP) retains coarse intervals containing
apparent motion. An object-centric world model (WM), implemented by
InteractFormer, then predicts object states and uses Hand-Centric Interaction
Weighting to localize task-state transitions within each interval. An event
clip (EC) preserves each confirmed transition and its temporal context, and
only this clip is passed to semantic reasoning, which decides whether to act or
wait.

In real-world episodes, EventGate reaches an appropriate-response rate
comparable to that of the strongest command-conditioned baseline and exceeds
that of an event-driven baseline. Further experiments
evaluate event selection under dynamic assembly backgrounds and the
integrated physical loop (Tables~\ref{tab:method-comparison}--\ref{tab:optical-flow-thresholds}
and Fig.~\ref{fig:outcome-failure-analysis}).

The contributions of this work answer the three questions in turn:
\begin{itemize}
    \setlength{\itemsep}{1pt}\setlength{\parskip}{0pt}
    \item \textbf{When to reason.} We introduce EventGate, an interaction-aware framework that initiates
    proactive assistance from observed events without a user-issued command,
    using coarse motion proposals and object-centric world-model confirmation
    to decide when semantic reasoning is invoked.
    \item \textbf{What counts as evidence.} We introduce Hand-Centric Interaction Weighting, a post-Transformer
    mechanism that combines attention rollout and spatial hand proximity to
    focus object-prediction error on active hand--object interactions under
    dynamic-background interference.
    \item \textbf{Whether it is enough.} We compare command-free and command-conditioned assistance on real-world
    tasks that require both acting and waiting, and analyze where each approach fails.
\end{itemize}

\section{Related Work}
\label{sec:related_work}

\subsection{Request-Driven Vision-Language-Action Systems}

Request-driven systems use a task cue to specify a goal and visual observations
to guide robot actions. RT-1 and RT-2 study scalable instruction-conditioned
control and the transfer of web knowledge to
action~\cite{Brohan2023RT1,Brohan2023RT2}. PaLM-E incorporates embodied
observations into multimodal reasoning~\cite{Driess2023PaLME}, and Open
X-Embodiment studies learning across heterogeneous robot datasets~\cite{OpenX2023}.
OpenVLA, $\pi_{0.5}$, SmolVLA, InstructVLA, and ECoT connect general-purpose visuomotor
control with instruction understanding and explicit
reasoning~\cite{Kim2024OpenVLA,Black2025Pi05,Shukor2025SmolVLA,Yang2025InstructVLA,Zawalski2024ECoT},
and ALFRED evaluates the translation of language into situated
action~\cite{Shridhar2020ALFRED}. Language-model planners connect stated goals
to skills, programs, or environment
feedback~\cite{Ahn2022SayCan,Liang2023CodeAsPolicies,Huang2022InnerMonologue}.
At the execution layer, reinforcement learning, learning from demonstrations,
spatially structured policies, action chunking, and diffusion policies provide
complementary routes to manipulation
skills~\cite{Levine2016EndToEnd,Kalashnikov2018QTOpt,Mandlekar2021Robomimic,Zeng2020Transporter,Shridhar2021CLIPort,Zhao2023ACT,Chi2023DiffusionPolicy}.
These systems strengthen the connection between a specified task and its
execution. EventGate addresses the case in which no task has been specified.

\subsection{Proactive and Event-Driven Assistance}

Proactive assistance moves the intervention trigger from a request to evidence
in human activity. Work on human--robot fluency emphasizes the temporal
coordination of human and robot actions~\cite{Hoffman2019Fluency}, making
intervention timing a substantive part of assistance. RoboOmni explores
proactive manipulation from multimodal context~\cite{Wang2025RoboOmni}. Liu et
al. use stabilized pre- and post-event observations to infer assistance goals in
a tabletop number-block task~\cite{Liu2026EventDriven} and later evaluate
state-change-driven assistance across multiple tabletop
tasks~\cite{Liu2026StateChanges}. EventGate shares this command-free setting but
localizes transitions inside ongoing motion by weighting object-prediction
errors according to hand--object relevance. EASE detects event boundaries from
the entropy of normalized feature-space prediction errors in a
perception--action loop~\cite{Chen2025EASE}. EventGate adapts this use of
prediction discrepancy to proactive manipulation, where the error signal must
follow the interaction rather than the whole scene.

Egocentric and procedural datasets capture the structure of such activity,
including object use, extended tasks, and
assembly~\cite{Damen2022EPICKitchens,Grauman2022Ego4D,Sener2022Assembly101,Ragusa2023MECCANO}.
They motivate event evidence that reflects changes in an ongoing activity,
rather than treating every visible movement as a new assistance need.

\subsection{Motion Proposals and Visual Grounding}

Optical flow measures apparent image motion through image constraints,
polynomial expansion, or learned dense
correspondences~\cite{Horn1981OpticalFlow,Farneback2003PolynomialExpansion,Dosovitskiy2015FlowNet,Teed2020RAFT}.
Motion magnitude is useful for proposing active intervals, but does not by
itself determine whether an activity has changed its task state. EventGate
therefore uses flow only for coarse proposals.

Once assistance is warranted, an inferred need must be connected to an
executable target. Category-based detectors localize known
objects~\cite{Ren2015FasterRCNN,Redmon2016YOLO,Carion2020DETR}, while CLIP,
Grounding DINO, and YOLO-World support language-conditioned
recognition~\cite{Radford2021CLIP,Liu2023GroundingDINO,Cheng2024YOLOWorld}, and
SAM and SAM2 provide promptable
segmentation~\cite{Kirillov2023SegmentAnything,Ravi2025SAM2}. For degraded or
incomplete observations, panoptic-level and thermal-to-color image translation
have been studied for recognition and visual
odometry~\cite{Zhang2023PanopticAware,Zhang2024PanopticLevel,Zhang2022Thermal},
and contrastive learning on point-cloud parts yields local geometric
features~\cite{Sha2026PointCloudParts}. In EventGate, grounding determines what
to deliver, while event gating determines when reasoning begins.

\subsection{Object-Centric Dynamics and Interaction Weighting}

Object-centric models decompose a scene into entity-level
representations~\cite{Burgess2019MONet,Greff2019IODINE,Engelcke2020GENESIS,Locatello2020SlotAttention}.
SAVi extends them to video~\cite{Kipf2022Conditional}, SlotFormer predicts
their temporal evolution~\cite{Wu2023SlotFormer}, and structured and latent
world models learn relations and predictive representations for
control~\cite{Watters2019CSWM,Hafner2021DreamerV2}. For event gating, the role
of prediction is to expose changes that warrant further interpretation.

Transformers model dependencies through
self-attention~\cite{Vaswani2017Attention,Dosovitskiy2021ViT}, and attention
rollout aggregates attention paths across layers~\cite{Abnar2020AttentionFlow}.
Hand-Centric Interaction Weighting uses this relational cue with the observed
hand as the reference for slot relevance, and applies the resulting weights to
the world-model prediction errors. This converts object-centric prediction into
an interaction-selective event score rather than a scene-wide anomaly score.

\section{Method}
\label{sec:method}

\subsection{Problem Formulation}
\label{sec:problem-formulation}

In request-driven assistance, a user command specifies both the moment and the
goal of an intervention. Without such a command, the robot must infer
both \emph{when} assistance may be useful and \emph{what} assistance is
appropriate from continuous visual observations. The system receives a causal
RGB stream, optionally complemented by a wrist-camera stream, and initiates
assistance from task-state transitions detected in these observations.

The system defines an event as a \emph{task-state transition}, not as a complete
cycle of motion followed by rest. This distinction allows event-driven
assistance to reassess the human's need during a continuing long-horizon action.
EventGate localizes each transition within a coarse motion candidate and
constructs a bounded event segment. A semantic planner then decides whether
assistance is warranted and, when required, produces an object-level plan for
grounded robot execution.

\subsection{System Overview}
\label{sec:system-overview}

\begin{figure*}[t]
  \centering
  \includegraphics[width=\textwidth]{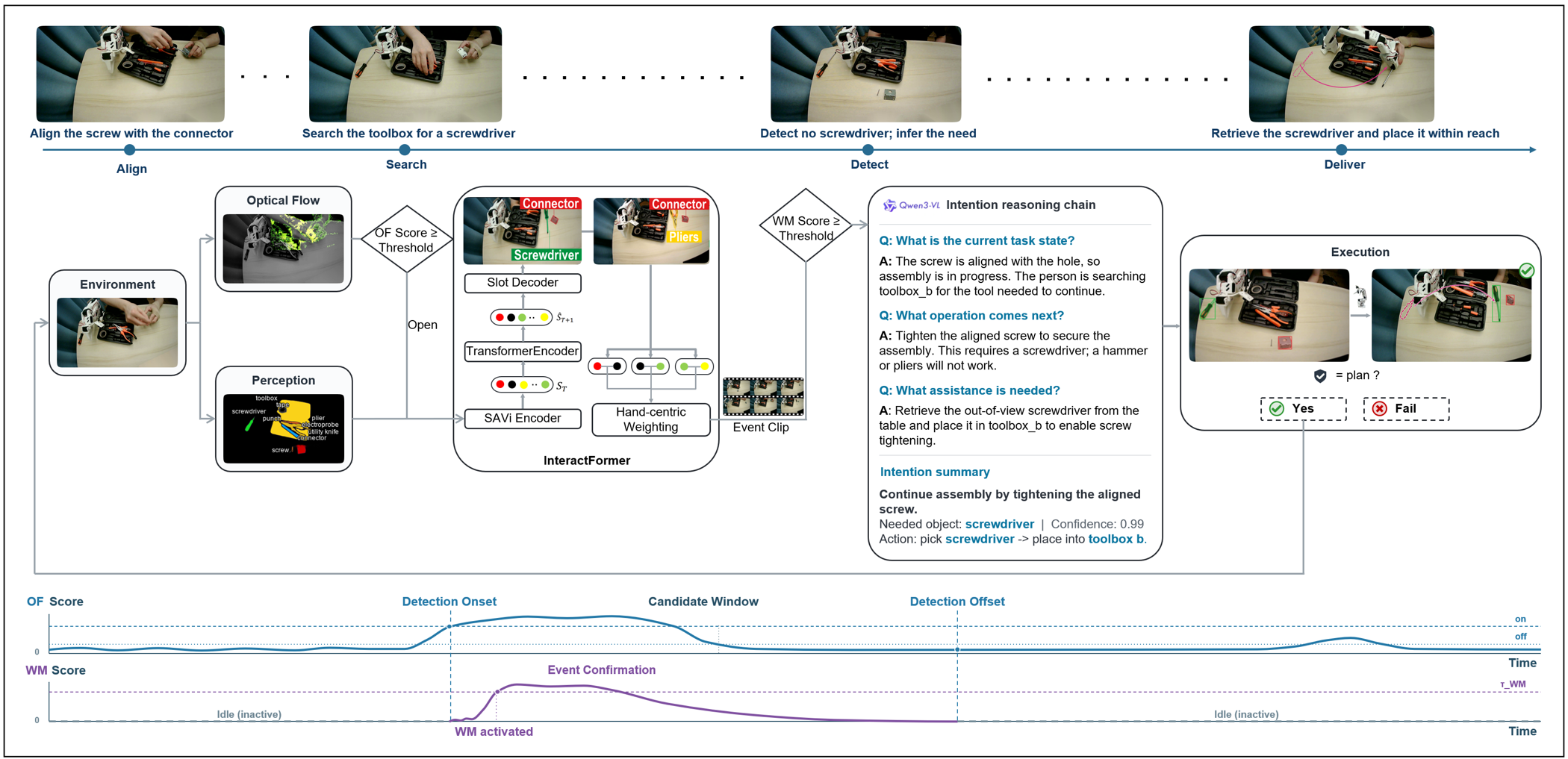}
  \caption{Schematic EventGate loop for proactive robotic assistance. RGB
  observations provide optical-flow motion proposals, which are confirmed by
  the InteractFormer world model. The resulting event clip (EC) and ID-indexed
  Map Book of workspace objects are supplied to Qwen3-VL to assess whether
  assistance is warranted and, when appropriate, generate a grounded action
  plan. The score traces illustrate the gating sequence schematically; the
  feedback paths show renewed observation after execution and reassessment
  following a failed action.}
  \label{fig:system}
\end{figure*}

In place of a user command, EventGate converts visual observations into selective
triggers for semantic reasoning through two successive gates followed by temporal
packaging (Fig.~\ref{fig:system}). The motion proposal gate (OP) opens coarse
candidate intervals. The object-centric world model (WM) confirms them: it
predicts future object states, derives rollout-based object relations, and
identifies a task-state transition within each candidate, while Hand-Centric
Interaction Weighting concentrates the score on the active hand--object relation.
The event clip (EC) then packages the transition and its temporal context for
semantic planning and grounded execution.

\subsection{Motion Proposal Gate}
\label{sec:op}

Running the second-stage world model continuously would spend computation on
visually static periods. OP therefore acts as the first gate and restricts
subsequent processing to intervals containing sufficient apparent motion. It computes dense Farneb\"ack optical flow~\cite{Farneback2003PolynomialExpansion}
$\mathbf{F}_t = \mathrm{Flow}(I_{t-1}, I_t)$ between consecutive third-person
frames resized to $320\times240$, and summarizes frame motion by the 90th
percentile of per-pixel flow magnitude:
\begin{equation}
m_t = P_{90}\!\left(\|\mathbf{F}_t\|_2\right).
\label{eq:op-score}
\end{equation}
Using hysteresis gating, a candidate opens when $m_t > \tau_h$ ($\tau_h=0.60$),
remains active while $m_t > \tau_l$ ($\tau_l=0.15$), and closes after
$T_{\mathrm{stable}}=1.0\,\mathrm{s}$ of continuous low motion
($m_t \le \tau_l$). OP delegates task semantics and transition localization to
WM, enabling the second gate to resolve task-state transitions within sustained
motion.

\subsection{Object-Centric World Model}
\label{sec:wm}

Apparent motion is not equivalent to task progress: hand motion, camera motion,
and object manipulation can all keep OP active. The object-centric WM therefore
acts as the second gate. SAVi encodes each observation $I_t$ into $K$ object slots
$\mathbf{S}_t = \{\mathbf{s}_t^{(j)}\}_{j=1}^{K}$ with
$\mathbf{s}_t^{(j)} \in \mathbb{R}^{D}$ ($K=6$, $D=128$) and decoded spatial
masks $M_t^{(j)} \in [0,1]^{H\times W}$~\cite{Kipf2022Conditional}. From a
causal history of $T_{\mathrm{hist}}=6$ frames
$\mathbf{S}_{t-T_{\mathrm{hist}}+1:t}$, SlotFormer autoregressively rolls out
$H_{\mathrm{roll}}=10$ future slot sets
$\hat{\mathbf{S}}_{t+1:t+H_{\mathrm{roll}}}$~\cite{Wu2023SlotFormer}.
We fine-tune SlotFormer on industrial assembly training data to adapt its
object-centric dynamics to the target manipulation domain. At rollout step
$h \in \{1,\dots,H_{\mathrm{roll}}\}$, the per-slot prediction discrepancy is
measured by the mean squared error:
\begin{equation}
\varepsilon_{t,h}^{(j)} = \frac{1}{D}\left\|\hat{\mathbf{s}}_{t+h}^{(j)} - \mathbf{s}_{t+h}^{(j)}\right\|_2^2.
\label{eq:slot-error}
\end{equation}

\subsection{InteractFormer and Hand-Centric Interaction Weighting}
\label{sec:hand-weighting}

InteractFormer denotes the industrially adapted SlotFormer equipped with
Hand-Centric Interaction Weighting. It retains SlotFormer's predictive
rollout and replaces uniform slot-error pooling with an aggregation focused
on the active hand--object interaction.

At rollout step $h$, let $\mathbf{R}^{(\ell)} \in \mathbb{R}^{(T_{\mathrm{hist}}K)\times(T_{\mathrm{hist}}K)}$
denote the head-averaged self-attention matrix of Transformer layer
$\ell \in \{1,\dots,L\}$ ($L=4$). Propagating attention across layers with
residual connections via attention rollout~\cite{Abnar2020AttentionFlow} gives
\begin{equation}
\tilde{\mathbf{R}}^{(\ell)} = \mathrm{row\_norm}\!\left(\mathbf{R}^{(\ell)} + \mathbf{I}\right), \quad
\mathbf{R}^{\mathrm{joint}} = \tilde{\mathbf{R}}^{(L)} \cdots \tilde{\mathbf{R}}^{(1)}.
\label{eq:attn-rollout}
\end{equation}
Extracting the last-frame slot queries of $\mathbf{R}^{\mathrm{joint}}$ and
summing over the $T_{\mathrm{hist}}$ key timesteps yields the slot-to-slot
relation matrix $\mathbf{A}_{t,h} \in \mathbb{R}^{K\times K}$.

Given a hand mask $H_{t,h} \in [0,1]^{H\times W}$ (obtained from an external
hand segmenter, or from a causal boundary-biased motion proxy when external
masks are unavailable), let $\langle X, Y\rangle = \sum_{u,v} X(u,v)Y(u,v)$
and $\|X\|_1 = \sum_{u,v} X(u,v)$ for nonnegative spatial maps. We identify
the hand-associated slot by maximum soft IoU with the decoded slot masks
$M_{t,h}^{(j)}$:
\begin{equation}
j_{\mathrm{hand}} = \arg\max_{j}
\frac{\langle M_{t,h}^{(j)}, H_{t,h}\rangle}{\|M_{t,h}^{(j)}\|_1 + \|H_{t,h}\|_1 - \langle M_{t,h}^{(j)}, H_{t,h}\rangle + \epsilon},
\label{eq:hand-slot}
\end{equation}
with hand-visibility indicator
$v_{t,h} = \mathbb{I}[\|H_{t,h}\|_1 > \epsilon]$ ($\epsilon = 10^{-6}$).
The normalized hand-to-slot attention cue is extracted from row $j_{\mathrm{hand}}$:
\begin{equation}
a_{t,h}^{(j)} = \frac{\max(A_{t,h}[j_{\mathrm{hand}}, j],\, 0)}{\sum_{k=1}^{K} \max(A_{t,h}[j_{\mathrm{hand}}, k],\, 0) + \epsilon}.
\label{eq:hand-attn}
\end{equation}
In parallel, we dilate $H_{t,h}$ via $k_p\times k_p$ max-pooling ($k_p=15$),
$\tilde{H}_{t,h} = \mathrm{Dilate}_{k_p}(H_{t,h})$, and compute each slot's
normalized spatial proximity to the hand neighborhood:
\begin{equation}
\tilde{p}_{t,h}^{(j)} = \frac{\langle M_{t,h}^{(j)}, \tilde{H}_{t,h}\rangle}{\|M_{t,h}^{(j)}\|_1 + \epsilon}, \quad
p_{t,h}^{(j)} = \frac{\tilde{p}_{t,h}^{(j)}}{\sum_{k=1}^{K} \tilde{p}_{t,h}^{(k)} + \epsilon}.
\label{eq:spatial-prox}
\end{equation}
We multiply the relational and spatial cues so that a non-hand slot receives
high weight only when both agree, and add a hand-slot prior $\beta=0.5$:
\begin{equation}
q_{t,h}^{(j)} = a_{t,h}^{(j)}\, p_{t,h}^{(j)} + \beta\,\mathbb{I}[j = j_{\mathrm{hand}}].
\label{eq:joint-rel}
\end{equation}
When $v_{t,h}=1$ and $\sum_{k=1}^{K} q_{t,h}^{(k)} > \epsilon$, we normalize
$f_{t,h}^{(j)} = q_{t,h}^{(j)} / \sum_{k=1}^{K} q_{t,h}^{(k)}$; otherwise
(when no hand is visible), $f_{t,h}^{(j)}$ falls back to uniform weighting
$1/K$. Mixing with a global floor $\alpha=0.1$ keeps background changes
observable:
\begin{equation}
w_{t,h}^{(j)} = \frac{\alpha}{K} + (1 - \alpha)\, f_{t,h}^{(j)}.
\label{eq:slot-weight}
\end{equation}
Finally, the weighted prediction error at rollout step $h$ is
\begin{equation}
e_{t,h} = \sum_{j=1}^{K} w_{t,h}^{(j)}\, \varepsilon_{t,h}^{(j)},
\label{eq:weighted-error}
\end{equation}
replacing uniform pooling $\frac{1}{K}\sum_{j=1}^{K}\varepsilon_{t,h}^{(j)}$.
Averaging $e_{t',h}$ over all overlapping rollout predictions covering frame
$t$ produces the raw frame-level event error $\bar{e}_{t}$. This
parameter-free weighting path preserves SlotFormer's predictive rollout while
suppressing background interference before temporal normalization and
thresholding.

\subsection{Weighted Error Normalization and Event Score}
\label{sec:weighted-normalization}

The magnitude of the weighted event error varies with scene content and
candidate duration, so a fixed raw-error threshold would not provide a stable
event score.
Over the causal history window
$\mathcal{H}_{t} = \{\bar{e}_{\max(0,t-W)},\dots,\bar{e}_{t-1}\}$
($W=45$ frames), we compute the running median
$\mu_{t} = \mathrm{median}(\mathcal{H}_{t})$ and median absolute deviation
$\mathrm{MAD}_{t} = \mathrm{median}(|\mathcal{H}_{t} - \mu_{t}|)$,
with scale $\sigma_{t} = 1.4826\,\mathrm{MAD}_{t}$ (falling back to
$\mathrm{std}(\mathcal{H}_{t}) + 10^{-8}$ when
$\mathrm{MAD}_{t} \le 10^{-9}$). The causal normalized response and
recent-peak confirmation score ($N_{\mathrm{peak}}=15$ frames) are
\begin{equation}
z_{t} = \max\!\left(0,\, \frac{\bar{e}_{t} - \mu_{t}}{\sigma_{t}}\right), \qquad
Z_{t} = \max_{t' \in [t - N_{\mathrm{peak}} + 1,\, t]} z_{t'}.
\label{eq:causal-zscore}
\end{equation}
A task-state transition is confirmed when $Z_{t} \ge \tau_{\mathrm{WM}}$
($\tau_{\mathrm{WM}} = 7.5$; hysteresis low threshold $2.7$). This causal
normalization adapts the score to the current scene while the recent-peak rule
preserves a transition when OP continues to report motion.

\subsection{Event Clip}
\label{sec:event-clip}

EC preserves the temporal context of each confirmed transition by converting
the coarse OP candidate and localized WM confirmation into a bounded event
segment. The state machine progresses from IDLE to
CANDIDATE when OP opens a proposal, to CONFIRMED when the second gate identifies
a transition, and to POST while the segment collects completion context. The
serialized segment contains pre-transition context, the candidate interval,
post-transition context, temporal boundaries, and the event-score trace. The
temporal extent is fixed by the evaluation protocol.

\subsection{Semantic Decision and Planning}
\label{sec:qwen-planning}

Qwen3-VL evaluates each detected task-state transition for an assistance
need~\cite{Bai2025Qwen3VL}. The planner receives the event clip (EC) together with
an ID-indexed Map Book. This object registry associates each object ID with
its semantic label, bounding box, segmentation-mask information, and available
grasp candidates. A fixed system prompt (Fig.~\ref{fig:experimental-interaction-sequences},
bottom) defines the structured output format, and no user-issued command is
provided. YOLO-World provides object detections and SAM2 provides
segmentation~\cite{Cheng2024YOLOWorld,Ravi2025SAM2}; mask information includes
geometric attributes and references to the stored masks. EC supplies the
temporal context, while the Map Book grounds object references in the workspace.
Given these inputs, the planner identifies the
current task state, infers the next operation, and returns either WAIT or an ACT plan.
An ACT plan specifies object-level operations and references to Map Book object IDs;
WAIT returns control to event observation. This interface separates semantic
decision making from the temporal trigger established by EventGate.

\subsection{ID-Based Grounding and Execution}
\label{sec:grounding-execution}

Grounded execution resolves each object ID in the action plan to one unique
Map Book entry and grasp candidate. The selected entry supplies the object
identity and grasp point used to
construct a robot-frame target from image coordinates, depth, and camera
calibration. The resolved target conditions the action-chunking
policy~\cite{Zhao2023ACT}; unresolved or ambiguous references are rejected.

\section{Experiments and Results}
\label{sec:experiments}

\subsection{Experimental Setting}

The evaluation proceeds step by step. We first ask whether observed events can
initiate appropriate assistance without a user command, then which components
make this possible, and finally where the
system still fails and whether it can complete a physical delivery. Three
protocols address these questions. First, a balanced real-world
method comparison assesses assistance outcomes against command-conditioned and
event-driven baselines in two SO101 task settings:
assembly and battery replacement. Each setting contains 50 episodes, with 25
ACT-target and 25 WAIT-target episodes.
Second, an aggregate ablation conducted primarily on
Assembly101~\cite{Sener2022Assembly101} and supplemented by a self-collected
assembly dataset tests event selection under dynamic assembly backgrounds.
Third, a separate screwdriver-delivery study evaluates the complete physical
loop.

\textbf{Implementation:}
OP uses the optical-flow configuration specified in Section~\ref{sec:op}.
The WM uses SAVi representations and a SlotFormer initialized from MECCANO-trained weights~\cite{Ragusa2023MECCANO,Wu2023SlotFormer} to predict object-centric
dynamics. The interaction-weighting mechanism is described in
Section~\ref{sec:hand-weighting}. The downstream stack uses
Qwen3-VL, YOLO-World, and SAM2~\cite{Bai2025Qwen3VL,Cheng2024YOLOWorld,
Ravi2025SAM2}; the action-chunking policy is trained for SO101 manipulation.

\textbf{Aggregate event-gating ablation:}
Assembly101 inputs use a fixed clip interface, with OP updated throughout each
clip. All variants retain the same normalization, thresholds, semantic
planner, grounding module, and execution policy. Each evaluated segment is
assigned an ACT or WAIT target. Event Detection Efficiency (EDE) measures the
proportion of triggered segments whose targets are ACT:
\begin{equation}
\mathrm{EDE}=\frac{N_{\mathrm{trig,ACT}}}{N_{\mathrm{trig}}}\times100\%,
\label{eq:ede}
\end{equation}
where $N_{\mathrm{trig}}$ counts all triggered segments and
$N_{\mathrm{trig,ACT}}$ counts those with an ACT target, irrespective of the
subsequent semantic decision.

Balanced Accuracy (BA) evaluates the final ACT/WAIT decisions across all
evaluated segments, including those that do not trigger semantic reasoning:
\begin{equation}
\mathrm{BA}=\frac{1}{2}\left(\frac{TP}{TP+FN}+\frac{TN}{TN+FP}\right)\times100\%.
\label{eq:ba}
\end{equation}
Here, $TP$ and $TN$ denote correct final ACT and WAIT decisions, respectively;
$FP$ denotes a final ACT decision for a WAIT target, and $FN$ denotes a final
WAIT decision for an ACT target. An untriggered segment is treated as WAIT,
contributing to $FN$ if its target is ACT and to $TN$ if its target is WAIT.
EDE is therefore the precision of the trigger, not the fraction of ACT-target
segments that trigger, while BA measures discrimination
across the complete evaluation set. The values in Table~\ref{tab:gating-ablation} are aggregate
results from the Assembly101-centered benchmark with supplementary
self-collected data.

Each ablation targets one system component. Removing OP tests the value of
first-stage coarse temporal gating. Removing WM tests the second-stage
object-centric confirmation. Removing EC tests the bounded temporal
representation used by the semantic decision. The \mbox{w/o Weighting}
configuration removes Hand-Centric Interaction Weighting and uniformly pools
slot prediction errors while retaining the same causal
normalization, recent-peak rule, event thresholds, and OP--WM--EC interfaces.
The Ours row denotes the full EventGate configuration with
InteractFormer as its world-model module.

\subsection{Qualitative Results}

\begin{figure*}[!t]
  \centering
  \includegraphics[width=\textwidth]{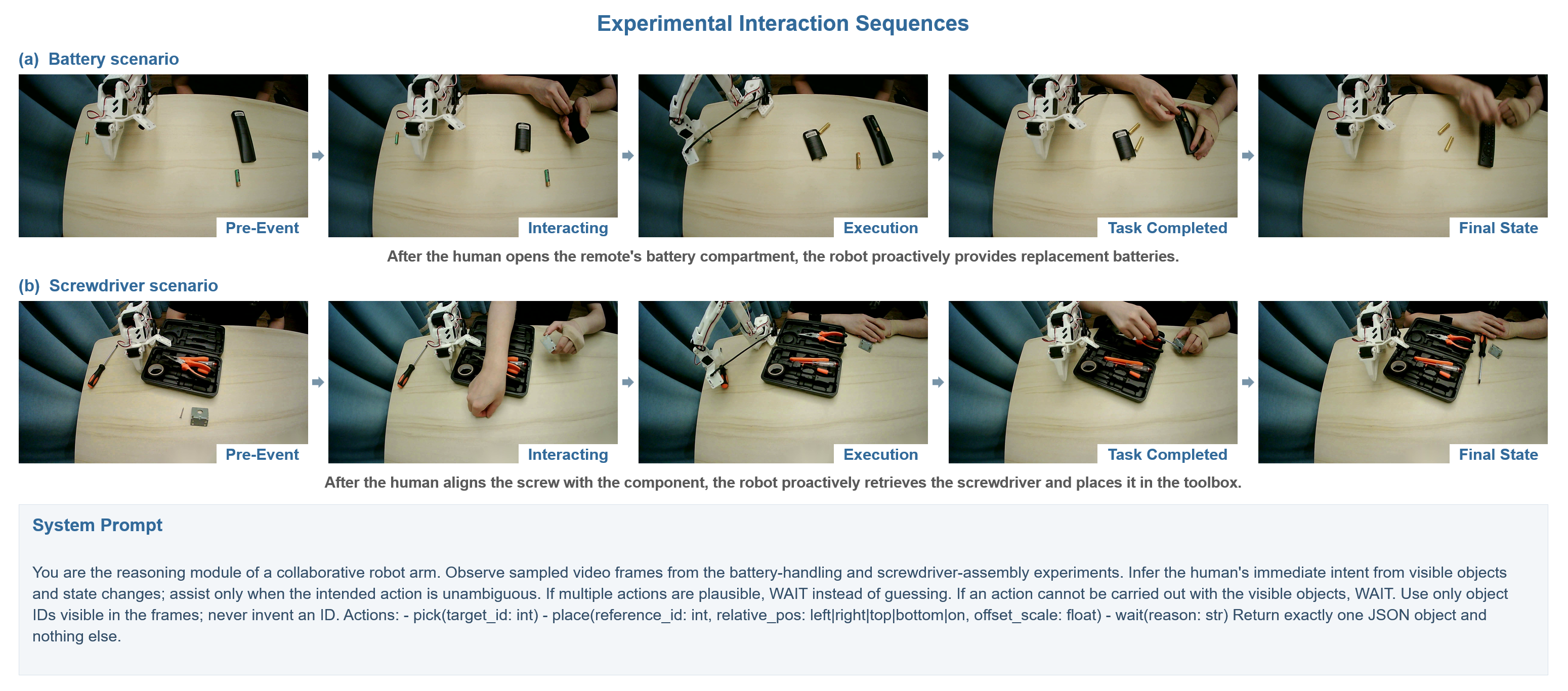}
  \caption{Experimental interaction sequences for the battery and screwdriver
  scenarios. Each sequence shows the pre-event, interaction, execution, task
  completion, and final-state stages used in the physical evaluation, together
  with the fixed system prompt supplied to the semantic planner (bottom).}
  \label{fig:experimental-interaction-sequences}
\end{figure*}

Figure~\ref{fig:experimental-interaction-sequences} presents representative
sequences from the battery-replacement and screwdriver-delivery settings.
The frames show pre-event context, human interaction, robot execution, task
completion, and the final state. These examples illustrate the temporal
context in which EventGate detects a task-state transition and executes a
grounded delivery action.

\subsection{Quantitative Results}

\subsubsection{Method Comparison}

\begin{table*}[!t]
  \caption{Method comparison on real-world SO101 assembly and battery-replacement tasks. Each task setting contains 50 balanced episodes, with 25 ACT-target and 25 WAIT-target episodes. Appropriate (\%) is the proportion of episodes in which the action decision matches the task requirement; ACT/WAIT/Fail reports the decision distribution, and latency is measured in seconds.}
  \label{tab:method-comparison}
  \centering
  \scriptsize
  \renewcommand{\arraystretch}{1.08}
  \setlength{\tabcolsep}{0pt}
  \begin{tabular*}{\textwidth}{@{\extracolsep{\fill}}lcccccc@{}}
    \toprule
    & \multicolumn{3}{c}{T1: Assembly}
    & \multicolumn{3}{c}{T2: Battery replacement} \\
    \cmidrule(lr){2-4} \cmidrule(lr){5-7}
    Method
    & Appropriate (\%)
    & \shortstack[c]{ACT/WAIT/Fail\\(\%)}
    & Latency (s)
    & Appropriate (\%)
    & \shortstack[c]{ACT/WAIT/Fail\\(\%)}
    & Latency (s) \\
    \midrule
    OpenVLA~\cite{Kim2024OpenVLA}
    & 74 & 36/38/26 & \textbf{10.37}
    & 82 & 40/42/18 & \textbf{10.71} \\
    $\pi_{0.5}$~\cite{Black2025Pi05}
    & 84 & \textbf{42}/42/16 & 10.54
    & 82 & 40/42/18 & 10.86 \\
    SmolVLA~\cite{Shukor2025SmolVLA}
    & 30 & 16/14/70 & 15.39
    & 24 & 12/12/76 & 15.62 \\
    InstructVLA~\cite{Yang2025InstructVLA}
    & 42 & 20/22/58 & 11.21
    & 46 & 24/22/54 & 11.38 \\
    Event-Driven~\cite{Liu2026StateChanges}
    & 76 & 38/38/24 & 11.77
    & 70 & 36/34/30 & 11.63 \\
    \textbf{Proposed (Ours)}
    & \textbf{86} & 40/\textbf{46}/\textbf{14} & 12.64
    & \textbf{88} & \textbf{42}/\textbf{46}/\textbf{12} & 12.59 \\
    \bottomrule
  \end{tabular*}
\end{table*}

Table~\ref{tab:method-comparison} compares EventGate with two types of baseline.
OpenVLA, $\pi_{0.5}$, SmolVLA, and InstructVLA are command-conditioned and
receive a task cue. The Event-Driven baseline and EventGate instead initiate
assistance from observed state changes, without a user-issued command.

EventGate achieves the highest Appropriate rate in both settings,
with 86\% for assembly and 88\% for battery replacement. Across both tasks, it
succeeds in 87 of 100 episodes, matching and slightly exceeding the strongest
command-conditioned baseline $\pi_{0.5}$ (83 of 100; two-sided Fisher's exact
test, $p=0.55$) despite operating without any user-issued command. Against the
Event-Driven baseline under the same command-free setting, EventGate delivers a
statistically significant gain of 14 percentage points (87 versus 73 of 100
episodes, two-sided Fisher's exact test, $p=0.02$).

EventGate also has the largest share of successful WAIT episodes in both tasks
(46\%, compared with at most 42\% for the baselines). This matters without a
command, because the robot must recognize when not to intervene. OpenVLA has the
lowest mean latency in both settings, and the latency of EventGate is about
1\,s higher than that of the Event-Driven baseline.

\subsubsection{Robust Event Gating under Dynamic Backgrounds}

\begin{table}[!t]
  \caption{Event-gating ablation under dynamic assembly backgrounds.}
  \label{tab:gating-ablation}
  \centering
  \footnotesize
  \renewcommand{\arraystretch}{1.08}
  \setlength{\tabcolsep}{0pt}
  \begin{tabular*}{\columnwidth}{@{\extracolsep{\fill}}lcc@{}}
    \toprule
    \parbox[c][2.3em][c]{1.8cm}{\raggedright Method} &
    \parbox[c][2.3em][c]{3.0cm}{\centering Event detection\\efficiency (\%) $\uparrow$} &
    \parbox[c][2.3em][c]{2.6cm}{\centering Balanced accuracy\\(\%) $\uparrow$} \\
    \midrule
    Random & 8.47 & 49.55 \\
    Sliding Window & 8.47 & \textbf{100.00} \\
    w/o EC & 57.36 & 70.48 \\
    w/o WM & 20.54 & 74.29 \\
    w/o OP & 61.07 & 86.67 \\
    w/o Weighting & 62.56 & 88.06 \\
    Ours & \textbf{70.29} & 90.04 \\
    \bottomrule
  \end{tabular*}
\end{table}

The comparison above shows that observed events can initiate assistance, but not
which part of the gate makes this possible. We therefore remove one component at
a time. EventGate reaches 70.29\% Event Detection Efficiency and 90.04\%
Balanced Accuracy. Without Hand-Centric Interaction Weighting, these metrics
fall to 62.56\% and 88.06\%, respectively. Sliding Window attains
100.00\% Balanced Accuracy but only 8.47\% Event Detection Efficiency,
illustrating the trade-off between decision accuracy and trigger selectivity
(Table~\ref{tab:gating-ablation}).

While Table~\ref{tab:gating-ablation} evaluates the end-to-end gating and
semantic-decision pipeline, Tables~\ref{tab:threshold-sensitivity}
and~\ref{tab:optical-flow-thresholds} isolate the threshold sensitivity of the
two gating stages independently on the experimental test set. In the
InteractFormer confirmation-threshold sweep
(Table~\ref{tab:threshold-sensitivity}), both Balanced Accuracy and recall peak
at $\tau_{\mathrm{WM}}=7.5$ (66.35\% and 67.76\%), matching the operating
point adopted in EventGate. Likewise, in the joint optical-flow sweep for the
first-stage motion proposal gate (Table~\ref{tab:optical-flow-thresholds}),
standalone stage accuracy (ACC) peaks smoothly at $\tau_l=0.15$ and
$\tau_h=0.60$ (37.36\%) and remains stable across neighboring threshold pairs,
supporting the robustness of the chosen hysteresis thresholds.

\begin{figure*}[!t]
  \centering
  \includegraphics[width=\textwidth]{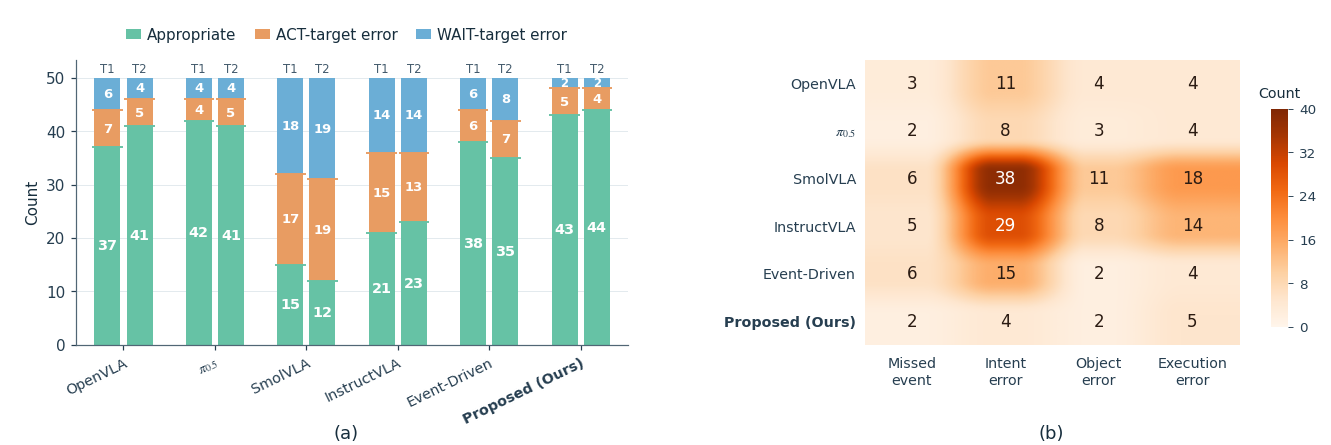}
  \caption{Method-level outcome distribution and failure-mode analysis. Panel (a)
  reports the counts of appropriate episodes, ACT-target errors, and WAIT-target
  errors for each method on assembly (T1) and battery replacement (T2), with 50
  episodes per task. Panel (b) decomposes the failure counts of each method into
  missed-event, intent, object, and execution errors.
  All counts are obtained from the corresponding per-trial evaluation records.}
  \label{fig:outcome-failure-analysis}
\end{figure*}

\begin{table}[!t]
  \caption{Sensitivity analysis of the world-model confirmation threshold
  in InteractFormer, measured on the experimental test set.}
  \label{tab:threshold-sensitivity}
  \centering
  \footnotesize
  \renewcommand{\arraystretch}{1.08}
  \setlength{\tabcolsep}{0pt}
  \begin{tabular*}{\columnwidth}{@{\extracolsep{\fill}}ccc@{}}
    \toprule
    InteractFormer threshold & Balanced accuracy (\%) $\uparrow$ & Recall (\%) $\uparrow$ \\
    \midrule
    5.0 & 56.84 & 61.92 \\
    5.5 & 59.17 & 63.47 \\
    6.0 & 61.42 & 65.18 \\
    6.5 & 63.08 & 66.36 \\
    7.0 & 64.71 & 67.08 \\
    7.5 & \textbf{66.35} & \textbf{67.76} \\
    8.0 & 65.48 & 67.21 \\
    8.5 & 63.96 & 66.13 \\
    9.0 & 62.27 & 64.84 \\
    \bottomrule
  \end{tabular*}
\end{table}

\begin{table}[!t]
  \caption{Joint sensitivity analysis of the low and high optical-flow
  thresholds in the motion proposal gate, reporting accuracy (ACC, \%) on the
  experimental test set. The selected operating point ($\tau_l=0.15$,
  $\tau_h=0.60$) is highlighted in bold.}
  \label{tab:optical-flow-thresholds}
  \centering
  \footnotesize
  \renewcommand{\arraystretch}{1.14}
  \setlength{\tabcolsep}{2.5pt}
  \begin{tabularx}{\columnwidth}{@{}l*{6}{>{\centering\arraybackslash}X}@{}}
    \toprule
    \textbf{ACC (\%) $\uparrow$} & \multicolumn{6}{c}{High threshold $\tau_h$} \\
    \cmidrule(l){2-7}
    Low threshold $\tau_l$ & 0.50 & 0.55 & \textbf{0.60} & 0.65 & 0.70 & 0.75 \\
    \midrule
    0.05 & \cellcolor{egHm0}32.91 & \cellcolor{egHm1}34.43 & \cellcolor{egHm2}35.26 & \cellcolor{egHm2}34.88 & \cellcolor{egHm1}33.72 & \cellcolor{egHm0}32.31 \\
    0.10 & \cellcolor{egHm2}34.86 & \cellcolor{egHm3}36.13 & \cellcolor{egHm4}36.72 & \cellcolor{egHm3}36.48 & \cellcolor{egHm2}35.54 & \cellcolor{egHm1}34.02 \\
    \textbf{0.15} & \cellcolor{egHm3}35.83 & \cellcolor{egHm4}36.76 & \cellcolor{egHm5}\textbf{37.36} & \cellcolor{egHm4}37.02 & \cellcolor{egHm3}36.14 & \cellcolor{egHm1}34.63 \\
    0.20 & \cellcolor{egHm2}35.51 & \cellcolor{egHm3}36.42 & \cellcolor{egHm4}37.05 & \cellcolor{egHm4}36.79 & \cellcolor{egHm3}35.88 & \cellcolor{egHm1}34.34 \\
    0.25 & \cellcolor{egHm1}34.66 & \cellcolor{egHm3}35.83 & \cellcolor{egHm3}36.47 & \cellcolor{egHm3}36.18 & \cellcolor{egHm2}35.26 & \cellcolor{egHm1}33.71 \\
    \bottomrule
  \end{tabularx}
\end{table}

The component removals separate the roles of OP, WM, and EC. Removing WM
produces the largest Event Detection Efficiency decrease, showing that motion
proposals alone cannot separate interaction-relevant changes from background
activity. Removing EC produces the largest Balanced Accuracy decrease,
supporting the role of ordered temporal evidence in ACT/WAIT reasoning.
Removing OP lowers both metrics, confirming the value of a low-cost candidate
proposal before hand-focused world-model scoring. Compared with Sliding Window,
a greater proportion of the segments triggered by EventGate are
assistance-relevant, focusing downstream reasoning on moments more likely to
warrant intervention.

\subsubsection{Failure-Mode Analysis}

We next examine where the system still fails.
Figure~\ref{fig:outcome-failure-analysis}(b) decomposes the failures across
both tasks. EventGate records 13 failures in 100 episodes, compared with 17
for $\pi_{0.5}$, 22 for OpenVLA, and 27 for the Event-Driven baseline. The
largest difference is in intent errors: EventGate records 4, half of the
next-lowest count (8, $\pi_{0.5}$). Relative to the Event-Driven baseline,
intent errors fall from 15 to 4 and missed events from 6 to 2, while
object errors are equal (2 each). Execution errors (5 versus 4 for OpenVLA, $\pi_{0.5}$, and the Event-Driven
baseline) account for the largest remaining share of EventGate's failures,
reflecting low-level manipulation variance rather than event-gating decisions.

\subsubsection{Full-System Physical Evaluation}
\label{sec:physical-evaluation}

Finally, we test whether the full loop can be carried through to delivery, using
a separate physical screwdriver-delivery protocol. Each trial runs the full perception, reasoning,
grounding, and execution pipeline. A trial is counted as successful when the
robot arm successfully grasps the target object and transfers it to the work
area. The complete system succeeds in 48 of 50 physical trials, for a 96\% task-success rate.

\section{Discussion}

EventGate addresses a timing problem that request-driven interaction leaves to
the user: deciding when assistance should begin. The comparison with
command-conditioned policies should be read in this light. These policies
receive a task cue, whereas EventGate must infer from observation both that help
is needed and what help is appropriate. Matching the strongest command-conditioned baseline ($\pi_{0.5}$) under this
more restrictive command-free setting demonstrates that observed hand--object
transitions carry sufficient task context to initiate timely assistance. Because
execution errors remain comparable across methods, the primary gains come from
more accurate event timing and intent inference rather than low-level control.

The Event-Driven baseline isolates a different question, because it also acts
without a command. The advantage of EventGate in this setting is concentrated in
missed-event and intent errors, the two categories most closely tied to
deciding when and why to assist. The ablations are consistent with this reading.
Interaction weighting improves both trigger precision and ACT/WAIT
discrimination relative to uniform slot-error pooling
(Table~\ref{tab:gating-ablation}). Removing the object-centric world model most
reduces the proportion of triggered segments that are assistance-relevant,
whereas removing the event clip most reduces downstream decision accuracy.
Detecting a task-state transition does not, by itself, establish that
intervention is appropriate.

Building on the physical validation in structured assembly and delivery tasks,
extending EventGate to broader multi-user and unstructured environments remains
an important next step. Because preferences over unsolicited assistance can vary
across individuals, incorporating personalized user modeling will further
improve real-world acceptance. Annotator-specific modeling, learning from missing judgments, and
tendency evaluation offer ways to preserve such individual
judgments~\cite{Zhang2026QuMAB,Zhang2026SimLabel,Zhang2025TendencyEvaluation}.
Local facial and acoustic cues could supplement the visual evidence used by the
gate~\cite{Zhang2024MicroEmo,Zhang2026AcoustEmo}, and generated gestures and
facial motion could let a robot signal its intent before
acting~\cite{Sha2026GesPolicy,Sha2026FacePolicy}.

\section{Conclusion}

We presented EventGate, a world model-based event-gating framework that
initiates robotic assistance from observed hand--object interactions instead of
user-issued commands. It combines coarse motion proposals with
interaction-weighted transition localization and invokes semantic reasoning
only on bounded event clips. In real-world assembly and battery replacement,
EventGate responded appropriately at a rate comparable to that of the strongest
command-conditioned baseline and higher than that of an event-driven baseline.
Together with the dynamic-background ablation and the physical delivery study,
these results support interaction-aware event gating as a way for robots to
assist at task-relevant moments without waiting to be asked.

\bibliographystyle{IEEEtran}
\bibliography{references}

\end{document}